%% file: main.tex
\documentclass[10pt,twocolumn,letterpaper]{article}
\usepackage[pagenumbers]{cvpr}
\usepackage{booktabs}
\input{preamble}
\newcommand{\suppresult}[2]{\mbox{$#1$\,{\fontsize{6.5}{7.5}\selectfont\textpm#2}}}
\definecolor{cvprblue}{rgb}{0.21,0.49,0.74}
\usepackage[breaklinks,colorlinks,allcolors=cvprblue]{hyperref}
\title{AtomBFM: A Humanoid Behavior Foundation Model with Composable and Extensible Control Atoms}
\input{authors}
\makeatletter
\patchcmd{\@maketitle}{\vskip .375in}{\vskip .12in}{}{}
\patchcmd{\@maketitle}{\vspace*{24pt}}{\vspace*{12pt}}{}{}
\makeatother
\hypersetup{
  pdftitle={AtomBFM: A Humanoid Behavior Foundation Model with Composable and Extensible Control Atoms},
  pdfauthor={Chao Yang, Yiqing Sun, Hao Huang, Chong Yu, Zhengquan Mao, Boyang Xing, Tao Chen}
}
\begin{document}
\maketitle
\preCutedStrip{\vspace{-18pt}}
\input{figures/teaser}
\preCutedStrip{}
\input{sec/0_abstract}
\vspace{-10pt}
\input{sec/1_introduction}
\input{sec/2_related_work}
\input{sec/3_method}
\input{sec/4_experiments}

\input{sec/5_conclusion}
{\small

\input{main.bbl}
}

\clearpage
\raggedbottom
\input{sec/X_suppl}

\end{document}

%% file: preamble.tex
\usepackage{cuted}

\usepackage{fix-cm}

\usepackage{microtype}

\makeatletter
\renewcommand\paragraph{\@startsection{paragraph}{4}{\z@}
  {-5pt plus -1pt minus -1pt}{-0.5em}
  {\normalfont\normalsize\bfseries}}
\renewcommand\subparagraph{\@startsection{subparagraph}{5}{1em}
  {-3pt plus -1pt minus -1pt}{-0.5em}
  {\normalfont\normalsize\bfseries\itshape}}
\makeatother


%% file: authors.tex
\author{%
  Chao Yang$^{1,2,*}$\quad Yiqing Sun$^{2,*}$\quad
  Hao Huang$^{3}$\quad Chong Yu$^{2}$\\[2pt]
  Zhengquan Mao$^{4}$\quad Boyang Xing$^{4}$\quad Tao Chen$^{1,2,\dagger}$\\[5pt]
  {\normalsize $^{1}$Shanghai Innovation Institute\quad
   $^{2}$College of Future Information Technology, Fudan University}\\
  {\normalsize $^{3}$New York University Abu Dhabi\quad
   $^{4}$Humanoid Robot (Shanghai) Co., Ltd.}\\[3pt]
  {\small\ttfamily 26113090073@m.fudan.edu.cn\quad eetchen@fudan.edu.cn}\\[2pt]
  {\small $^{*}$Equal contribution.\qquad $^{\dagger}$Corresponding author.}%
}

%% file: figures/teaser.tex
\begin{strip}
    \centering
    \includegraphics[width=\linewidth]{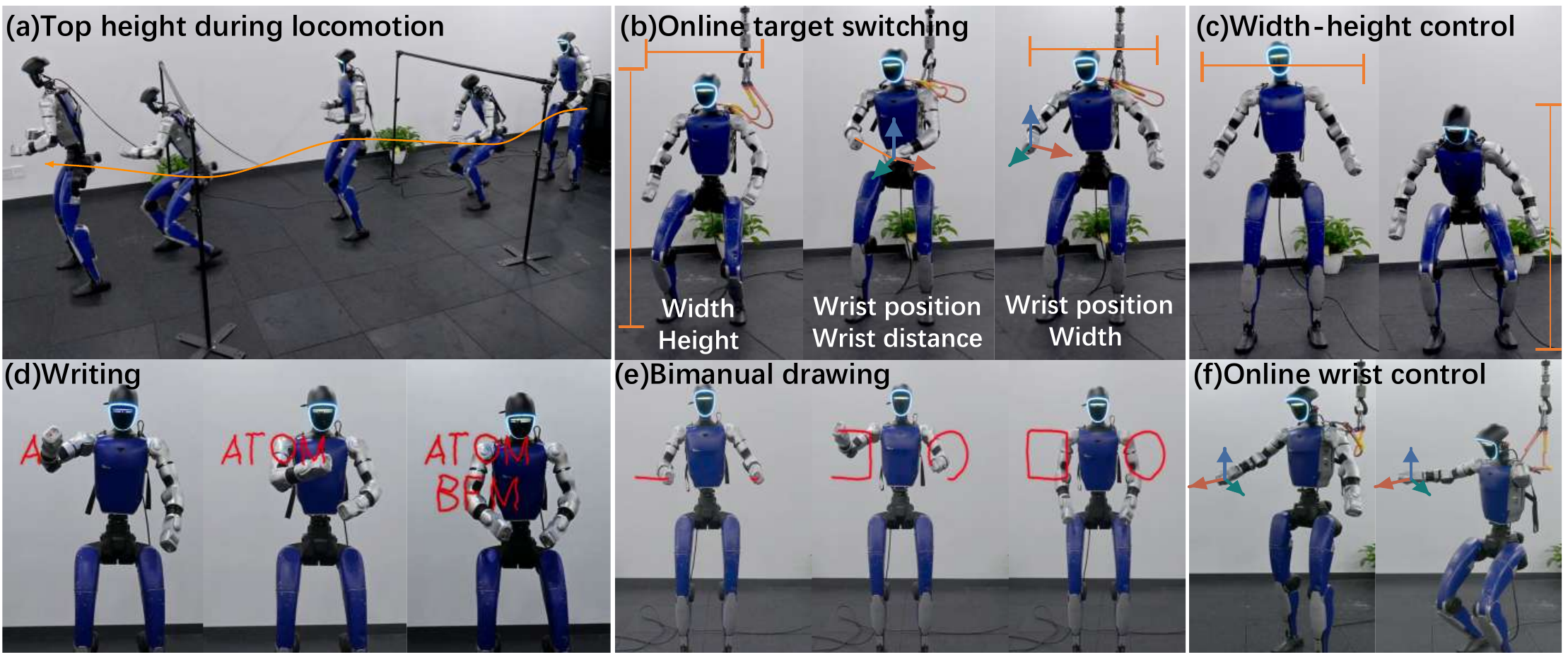}
    \captionsetup{hypcap=false}
    \captionof{figure}{\textbf{AtomBFM on a real Unitree G1 robot.} (a) Adjusting top height during locomotion to pass beneath bars. (b) Switching active atoms online from body width and top height to wrist position and wrist distance, and then to wrist position and body width. (c) Controlling body width and top height through arm positioning and crouching. (d) Following a wrist trajectory to write ATOMBFM. (e) Simultaneously drawing a square and a circle with the two hands. (f) Adjusting whole-body posture in response to online changes in wrist targets.}
    \captionsetup{hypcap=true}
    \label{fig:teaser}
\end{strip}

%% file: sec/0_abstract.tex
\begin{abstract}
Humanoid behavior foundation models (BFMs) learn diverse whole-body behaviors through motion tracking. However, these models remain limited in precisely controlling quantities such as wrist position and body orientation, composing their targets, and extending control to new quantities. We introduce \textbf{AtomBFM}, a humanoid BFM built on composable and extensible control atoms. Each atom represents a control quantity with an independently specifiable target value. Users can select, combine, and modify atom targets online, enabling tasks ranging from hand reaching to whole-body motion tracking. Inspired by the pretraining and post-training paradigm of large language models, AtomBFM combines partial commands with whole-body reference rewards during pretraining to learn a coordination prior. Reference-free post-training then improves target execution using static and dynamic targets constructed from the robot model and task rewards from online simulation. The same procedure extends control to new quantities without motion demonstrations. Experiments show that AtomBFM combines accurate whole-body motion tracking with substantially lower control errors than baselines across static and dynamic control of individual atoms, target composition, and online target editing. We validate coordinated control of multiple targets, online target modification, and extended atom control on a real Unitree G1 robot.
\end{abstract}

%% file: sec/1_introduction.tex
\section{Introduction}
\label{sec:intro}

Practical humanoid control tasks require accurate control of positions, orientations, and distances specified by users. For example, a robot may need to move its wrist to a specified position while maintaining a desired orientation, or independently control its direction of travel and root heading. These local targets do not specify a complete motion and must be achieved through whole-body coordination. Reference motion imitation provides an effective way to learn such coordination~\cite{peng2018deepmimic,luo2023phc,ji2026exbody2,he2025asap}, while recent humanoid behavior foundation models integrate diverse whole-body behaviors through motion learning at scale~\cite{zeng2026scalebfm,luo2025sonic,chen2026holomotion}. Translating these motion capabilities into accurate, composable, and extensible control of quantitative targets is a key challenge for practical applications.

Sparse command and multimodal control methods already enable whole-body control from partial body targets~\cite{tessler2024maskedmimic,he2025omnih2o,dugar2025mhc,he2025hover,li2026anybody}. Existing methods mainly learn to control predefined types of targets, whereas practical tasks also require accurate execution of target combinations and extension to new control quantities.

To this end, we introduce AtomBFM, a humanoid behavior foundation model built on composable control atoms. Each atom represents a control quantity with an independently specifiable target value. Users express control requirements by selecting, combining, and modifying atom targets online. AtomBFM is inspired by the pretraining and post-training paradigm of large language models~\cite{ouyang2022training}. Motion tracking pretraining establishes a prior for whole-body coordination. Reference-free post-training improves direct control accuracy using targets constructed from the robot model and task rewards, while KL regularization preserves whole-body coordination. The same post-training procedure supports adding control atoms, allowing their targets to be combined with existing targets without collecting motion demonstrations for the newly introduced atoms.

Experiments show that AtomBFM supports accurate whole-body motion tracking and control of selected quantities. After post-training, static and dynamic position errors for individual atoms are both less than half those of the strongest baseline. AtomBFM also achieves the lowest errors on target composition and online target editing tasks. The model also learns to control new quantities. We further validate coordinated control of multiple targets, online target modification, and control with extended atoms on a real Unitree G1 robot.

Our main contributions are as follows:
\begin{itemize}
    \interlinepenalty=10000
    \item We introduce AtomBFM with composable control atoms for accurate control of specified quantities, supporting target composition and online modification.
    \item We develop a learning framework combining motion tracking pretraining with reference-free post-training to achieve accurate direct control while maintaining \mbox{whole-body coordination.}
    \item We introduce a general procedure for extending the atom vocabulary, enabling control of new quantities and the composition of new and existing targets without motion demonstrations.
\end{itemize}

%% file: sec/2_related_work.tex
\section{Related Work}
\label{sec:related_work}

\paragraph*{Motion Tracking.}
Reference motion imitation is an effective approach to learning diverse whole-body behaviors. Early work used reinforcement learning to enable physically simulated characters to reproduce reference clips, while subsequent studies expanded motion coverage and improved sustained tracking and fall recovery~\cite{peng2018deepmimic,chentanez2018physics,won2020scadiver,luo2023phc}. This paradigm was later applied to expressive whole-body control and teleoperation on real humanoid robots~\cite{cheng2024exbody,ji2026exbody2,he2024h2o,fu2025humanplus,liao2026beyondmimic}, with sim-to-real dynamics adaptation further improving the transfer of agile skills~\cite{he2025asap}. Recent research on general motion tracking has extended the capabilities of a single policy along several dimensions, including skill diversity, highly dynamic execution, model scale, and training efficiency~\cite{chen2025gmt,yin2025unitracker,wang2026omnixtreme,chen2026holomotion,liao2026supermimic}. Yet moving from reference motion imitation to direct control requires addressing how to specify and combine targets for physical quantities without full reference trajectories, as well as how to design training signals for these targets.

\paragraph*{Behavior Foundation Models.}
Motion priors support control guided by task objectives~\cite{xu2023adaptnet}. For physically simulated characters, AMP combines adversarial style rewards with task rewards~\cite{peng2021amp}, while other methods learn reusable skill embeddings or latent motion spaces~\cite{peng2022ase,tessler2023calm,luo2024pulse}. Humanoid behavior foundation models explore masked goal interfaces~\cite{zeng2025bfm4humanoid,zeng2026scalebfm}, shared motion encodings~\cite{luo2025sonic}, and unsupervised behavioral latent spaces~\cite{li2026bfmzero,tirinzoni2025fb_cpr}. Related sparse control methods support partial body targets and teleoperation~\cite{he2025omnih2o,dugar2025mhc}. MaskedMimic and HOVER use commands derived from reference motions and tracking expert distillation for motion inpainting in simulated characters and multimodal control on real humanoid robots, respectively~\cite{tessler2024maskedmimic,he2025hover}. AnyBody instead learns latent residuals for individual tasks on a frozen controller~\cite{li2026anybody}. AtomBFM directly optimizes a shared policy conditioned on atoms through reference-free post-training with robot model targets and task rewards, improving direct control accuracy and extending the atom vocabulary without motion demonstrations.

%% file: sec/3_method.tex
\section{Method}
\label{sec:method}

\begin{figure*}[t]
    \centering
    \includegraphics[width=\textwidth]{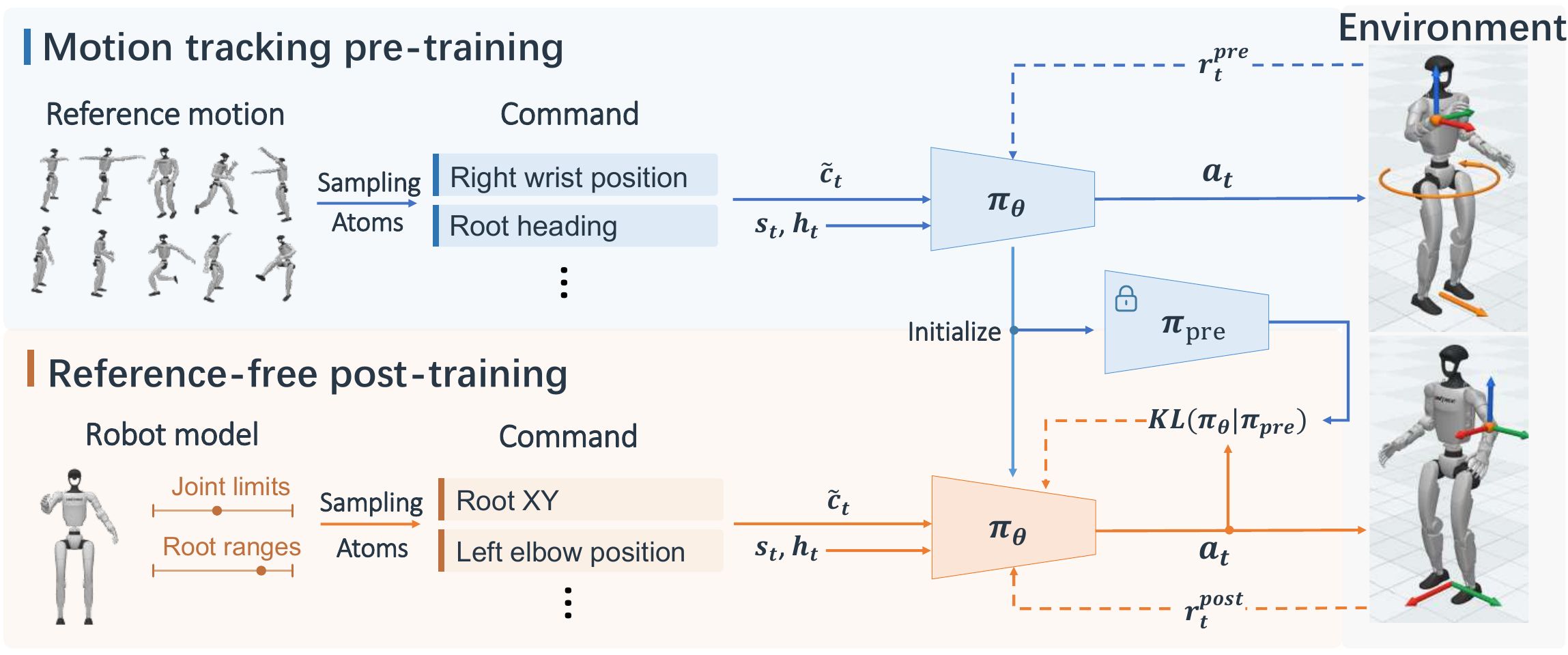}
    \caption{\textbf{Overview of AtomBFM's two-stage learning framework.} Commands comprise selected atoms and their targets, sampled from reference motions during pretraining and constructed using the robot model during post-training. Task rewards improve command execution, while KL regularization toward the frozen pretrained policy preserves whole-body coordination. Here, $\tilde c_t$, $s_t$, and $h_t$ denote the encoded command, current proprioceptive state, and history of observations and actions, respectively. The trainable policy $\pi_\theta$ outputs action $a_t$, while $\pi_{\mathrm{pre}}$ is the frozen pretrained policy. The rewards $r_t^{\mathrm{pre}}$ and $r_t^{\mathrm{post}}$ correspond to pretraining and post-training, respectively.}
    \label{fig:training_overview}
\end{figure*}

\subsection{Problem Formulation}
\label{sec:problem_formulation}

We represent the robot in terms of 13 body parts, comprising the left and right hips, knees, ankles, shoulders, elbows, and wrists, as well as the torso. Each part is associated with position and orientation targets. We additionally define four root control quantities, namely horizontal position, height, heading, and tilt. We define each control quantity with an independently specifiable target as a control atom, yielding 30 atoms in total. For example, wrist position and wrist orientation are two distinct atoms, whereas a desired wrist position is a target value.

The control atoms form a vocabulary $\mathcal V=\{v_1,\ldots,v_N\}$, where $v_i$ denotes the atom with index $i$ and $N$ is the vocabulary size. New atoms, such as robot top height or the distance between the two wrists, can be introduced to accommodate new control requirements.

At time $t$, a control command $c_t$ consists of selected atoms and their target values at specified times. Let $\mathcal I_t\subseteq\{1,\ldots,N\}$ denote the set of selected atom indices. For each atom $v_i$, $f_i$ computes the current value of its control quantity from the robot's root pose and joint positions. For example, it obtains a body position through forward kinematics or computes the distance between the two wrists.

A command can specify a target to be reached at a given time without prescribing the intermediate path, or a sequence of targets to be tracked at specified times over an interval. Let $\mathcal T_t$ denote the set of target times specified by the command, and let $y_{i,\tau}$ denote the target value of atom $v_i$ at time $\tau$. Both forms can be represented as
\begin{equation}
\label{eq:atom_command}
c_t=\left(\mathcal I_t,\,\mathcal T_t,\,\{y_{i,\tau}\}_{i\in\mathcal I_t,\,\tau\in\mathcal T_t}\right).
\end{equation}
For goal reaching, $\mathcal T_t$ contains a single target time. For trajectory tracking, it contains multiple target times over an interval. Targets can be extracted from reference motions or specified directly by a task, and users can change the selected atoms and their targets during execution.

\subsection{Whole-Body Policy Conditioned on Atoms}
\label{sec:command_interface}

\begin{figure}[t]
    \centering
    \includegraphics[width=0.82\linewidth]{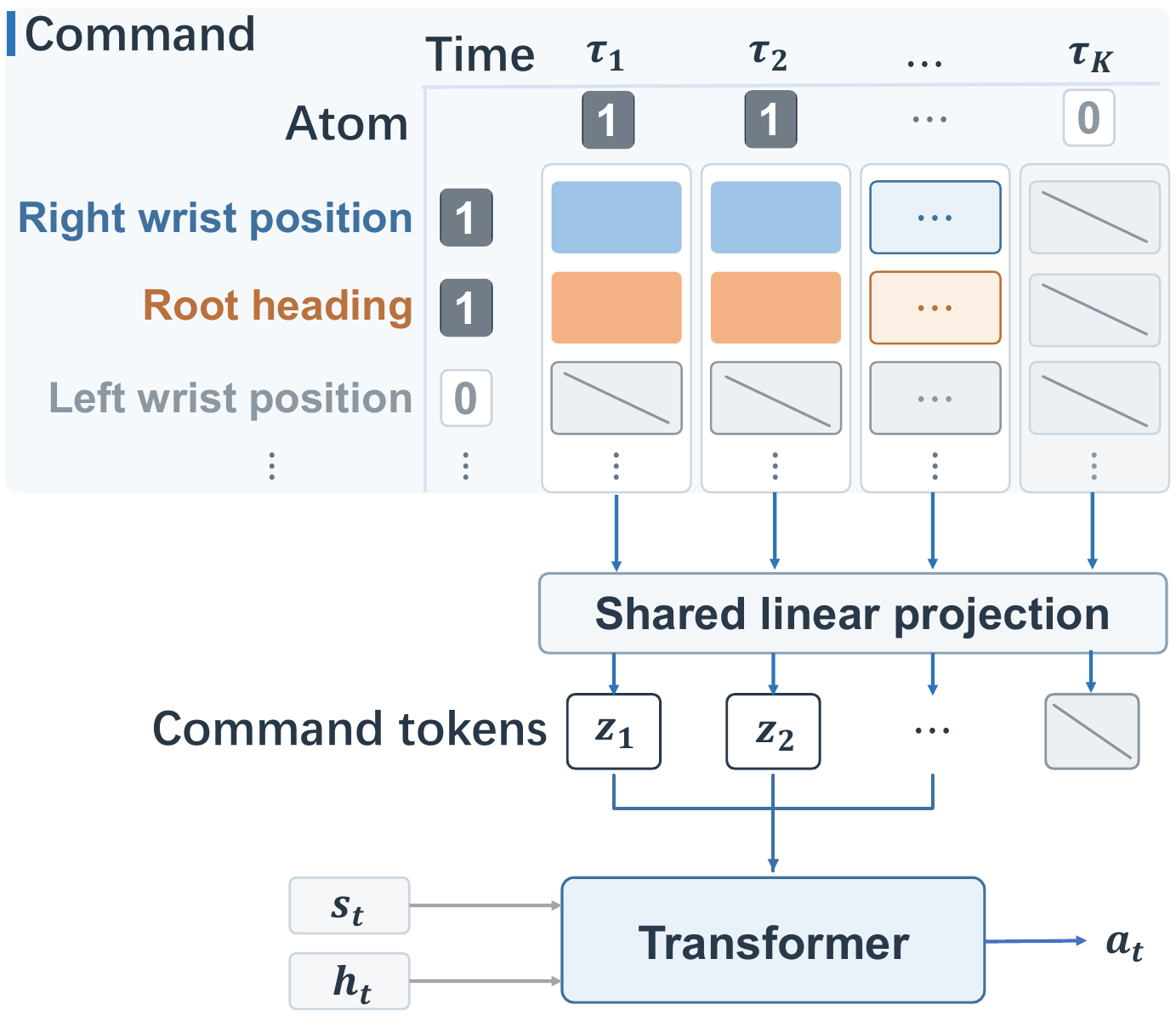}
    \caption{\textbf{Command representation and policy architecture.} Target features are organized by atom and $K$ target time slots, with binary indicators marking active atoms and valid slots. A shared linear projection produces one command token per time slot. The Transformer takes valid command tokens, $s_t$, and $h_t$ as inputs and outputs $a_t$. Slashed boxes denote masked entries.}
    \label{fig:atom_command_interface}
\end{figure}

As shown in Figure~\ref{fig:atom_command_interface}, the command input is organized along atom and target time dimensions. For each target time $\tau_k$, we concatenate the target features of all atoms, their activation indicators, and the relative time $\tau_k-t$. Binary indicators specify which atoms are active and which time slots are valid. Features of inactive atoms are set to zero. Together, the inputs across time slots and their validity indicators form the command representation $\tilde c_t$. For body position and orientation atoms, the features include the targets and their deviations from the current state, both in the root frame.

A linear projection shared across target times maps the input at each $\tau_k$ to a command token $z_k$, and tokens corresponding to invalid time slots are masked out. The Transformer~\cite{vaswani2017attention,zeng2026scalebfm} takes the valid command tokens, the current proprioceptive state $s_t$, and the history of observations and actions $h_t$ as input and outputs the action $a_t$.

\subsection{Motion Tracking Pretraining}
\label{sec:learning_control}

Motion tracking pretraining (Figure~\ref{fig:training_overview}) conditions the policy on partial commands and uses whole-body reference rewards as supervision, enabling it to track specified targets while learning a prior for whole-body coordination.

\paragraph*{Reference motions and command sampling.}
In each training episode, we sample a retargeted reference motion and a set of atoms, then extract the selected atoms' values at the target times to construct the command. Atom sampling combines uniform sampling with adaptive sampling based on tracking errors collected during training.

\paragraph*{Pretraining rewards.}
The training reward combines a whole-body reference reward, a tracking reward for the selected atoms, and auxiliary terms:
\begin{equation}
\label{eq:pretraining_reward}
r_t^{\mathrm{pre}} = \alpha(n)\,r_t^{\mathrm{ref}} + \beta(n)\,r_t^{\mathrm{atom}} + r_t^{\mathrm{aux}},
\end{equation}
where $n$ is the number of completed training iterations, and $\alpha(n)$ and $\beta(n)$ weight the two tracking rewards. The whole-body reference reward $r_t^{\mathrm{ref}}$ measures agreement with the reference motion. Its supervision also covers body variables not constrained by the command, guiding whole-body coordination. The atom reward $r_t^{\mathrm{atom}}$ depends only on the execution errors of the selected atoms and emphasizes accurate tracking of their targets. The auxiliary terms $r_t^{\mathrm{aux}}$ include motion regularization and a survival reward.

During training, $\alpha(n)$ gradually decreases while $\beta(n)$ increases, shifting the optimization emphasis from whole-body reference tracking toward accurate execution of specified targets. The whole-body reference reward remains active to guide coordination. We train the policy with PPO~\cite{schulman2017ppo} using this reward and denote the resulting policy by $\pi_{\mathrm{pre}}$.

\subsection{Reference-Free Post-Training}
\label{sec:reference_free_post_training}

Pretraining establishes a prior for whole-body coordination, but its control targets and supervision still come from reference motions. Inspired by the pretraining and post-training paradigm of large language models~\cite{ouyang2022training}, we initialize the current policy $\pi_\theta$ from the pretrained policy $\pi_{\mathrm{pre}}$ and continue optimizing the same model through task rewards to improve the execution of directly specified targets. This stage uses no reference motion data.

\paragraph*{Commands constructed using the robot model.}
Unlike pretraining, which extracts targets from reference motions, post-training directly samples atom targets using the robot model and predefined ranges. For atoms associated with body parts, we sample robot configurations within joint limits and compute the corresponding targets through $f_i$, for example by obtaining body positions and orientations through forward kinematics. Root targets are sampled within predefined ranges. Each training command selects one or two atoms and specifies static or dynamic targets. The sampled configurations are used only to extract targets for the selected atoms, not as whole-body reference poses.

\paragraph*{Post-training rewards.}
We average the tracking rewards over the selected atoms and add a joint success reward and auxiliary terms:
\begin{equation}
\label{eq:post_training_reward}
r_t^{\mathrm{post}}
= \frac{1}{|\mathcal I_t|}\sum_{i\in\mathcal I_t}r_{i,t}
+ r_t^{\mathrm{succ}} + r_t^{\mathrm{aux}}.
\end{equation}
Here, $r_{i,t}$ is computed from the current execution error of atom $i$, $r_t^{\mathrm{succ}}$ rewards all selected targets being achieved simultaneously, and $r_t^{\mathrm{aux}}$ retains auxiliary terms such as motion regularization. Unlike pretraining, this reward contains no whole-body reference reward, and the learning objective is determined by the command's control requirements.

\paragraph*{Regularization with a frozen policy.}
To preserve the whole-body motion prior during post-training, we freeze the pretrained policy $\pi_{\mathrm{pre}}$ and apply KL regularization to the current policy $\pi_\theta$. On training data collected by the current policy, both policies receive the same inputs $(s_t,h_t,\tilde c_t)$, and KL regularization constrains the difference between their action distributions under these inputs. Only the current policy is updated, with the objective
\begin{equation}
\label{eq:post_training_loss}
\begin{aligned}
\mathcal L_{\mathrm{post}}
&= \mathcal L_{\mathrm{PPO}} + \lambda_{\mathrm{KL}}\,
\mathbb E_{\mathcal D_\theta}\!\left[
\frac{1}{d_a}D_{\mathrm{KL}}(\pi_\theta\Vert\pi_{\mathrm{pre}})
\right].
\end{aligned}
\end{equation}
Here, $\mathcal L_{\mathrm{PPO}}$ is the PPO loss based on the post-training reward above, $\mathcal D_\theta$ denotes training data collected online by the current policy, $d_a$ is the action dimension used to normalize the KL term, and $\lambda_{\mathrm{KL}}$ controls the regularization strength.

\subsection{Extending the Control Vocabulary}
\label{sec:vocabulary_extension}

\begin{figure}[t]
    \centering
    \includegraphics[width=\linewidth]{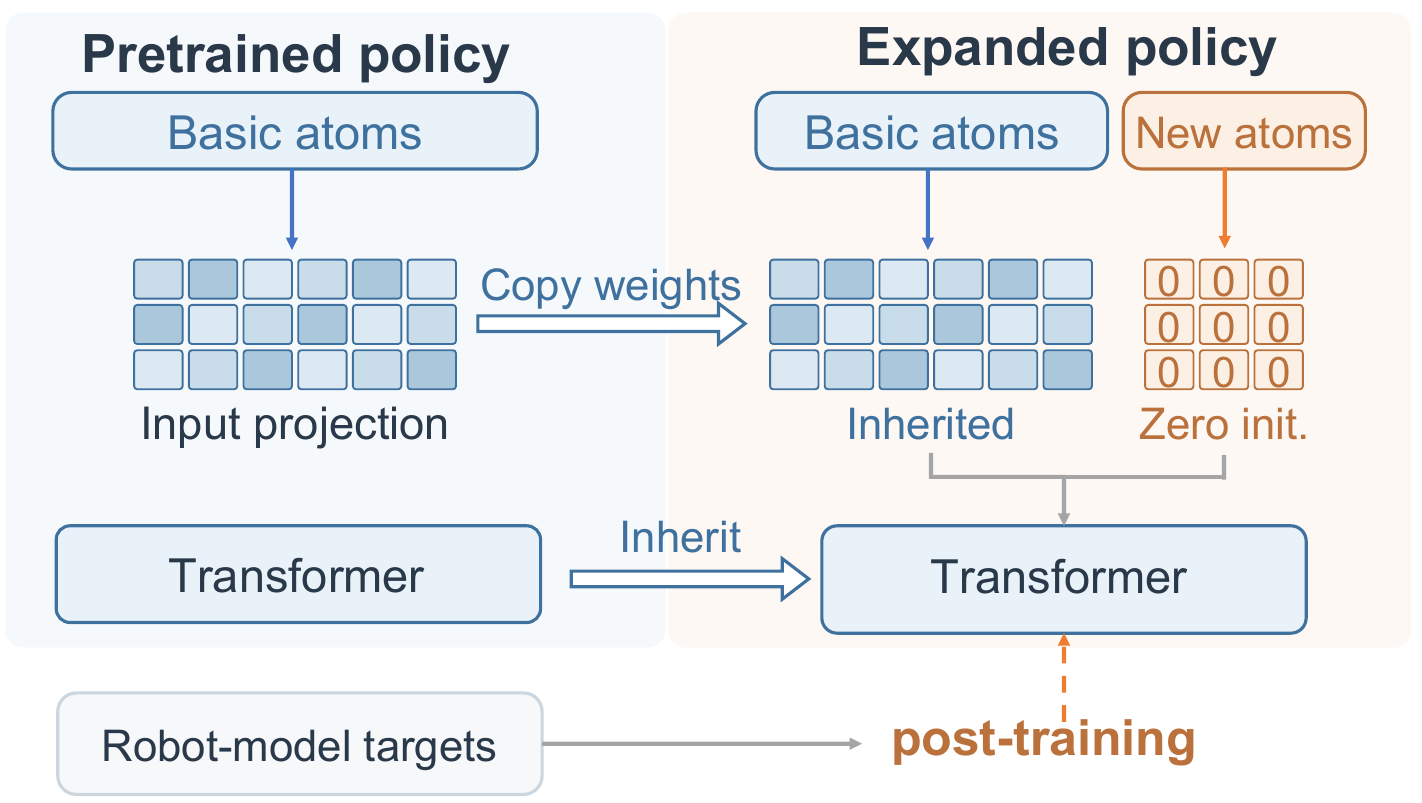}
    \caption{\textbf{Control vocabulary extension through input expansion, parameter inheritance, and reference-free post-training.}}
    \label{fig:vocabulary_extension}
\end{figure}

After pretraining, AtomBFM can incorporate new control atoms into the same model, extending its capabilities beyond the basic vocabulary. The policy learns to control the new atoms through reference-free post-training in Sec.~\ref{sec:reference_free_post_training}, without motion demonstrations.

\paragraph*{Expansion and learning.}
As shown in Figure~\ref{fig:vocabulary_extension}, we add the target features and activation indicators of the new atoms to the pretrained policy's command representation and expand the input projection layer accordingly. Projection weights for existing inputs and all other policy parameters are inherited from the pretrained policy, while projection weights for new inputs are initialized to zero. We then construct targets using the robot model and post-train all policy parameters following Sec.~\ref{sec:reference_free_post_training}. Training commands cover basic atoms, new atoms, and their combinations, allowing new atoms to be used individually or together with basic atoms.

The expanded policy retains KL regularization against the frozen pretrained policy. Since the pretrained policy has not learned to control the new atoms, we mask their target features and activation indicators in the command inputs to both policies when computing KL.

\begin{figure}[t]
    \centering
    \includegraphics[width=0.9\linewidth]{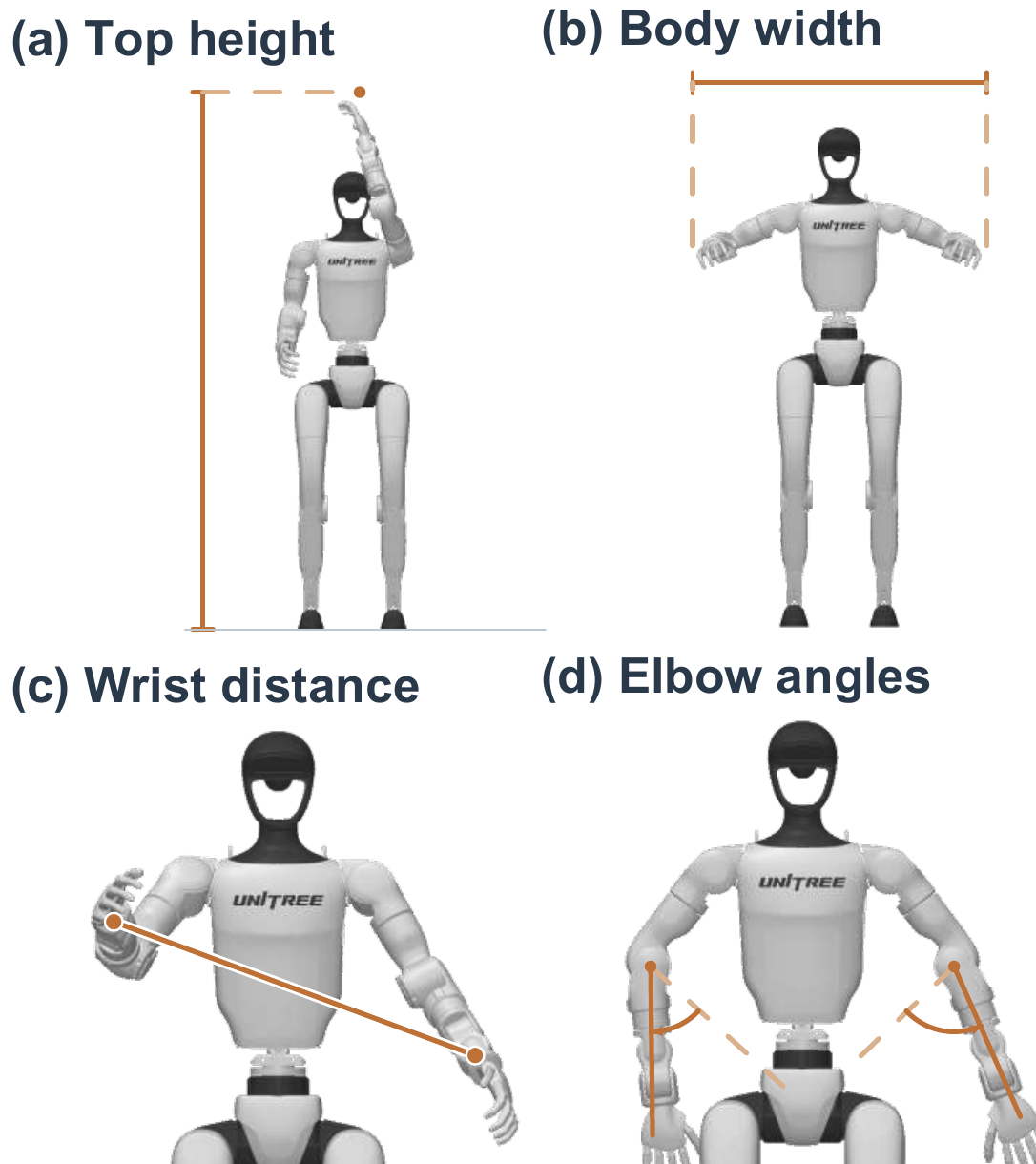}
    \caption{\textbf{Five new control atoms, including (a) top height, (b) body width, (c) wrist distance, and (d) left and right elbow angles.}}
    \label{fig:extended_atom_geometry}
\end{figure}

\paragraph*{Examples of new atoms.}
Figure~\ref{fig:extended_atom_geometry}(a)--(d) illustrates the five new atoms, which cover three types of control requirements: whole-body geometric dimensions, relations between body parts, and local joint configurations. Top height specifies the height of the highest point of the robot's geometric envelope above the ground, distinct from root height in the basic vocabulary. Body width specifies the span of this envelope along the pelvis's lateral axis. Wrist distance specifies the Euclidean distance between the left and right wrist positions. Left elbow angle and right elbow angle specify the corresponding elbow joint angles and form two independently controllable atoms.

%% file: sec/4_experiments.tex
\section{Experiments}
\label{sec:experiments}

\subsection{Experimental Setup}
\label{sec:experimental_setup}

\input{tables/whole_body_tracking}

\input{tables/direct_control}

\paragraph*{Platform and training.}
We use the 29-DoF Unitree G1~\cite{unitreeg1} as our robot platform. Training and simulation experiments are conducted in Isaac Lab~\cite{mittal2025isaaclab}. We collect reference motions from eight datasets, including AMASS~\cite{mahmood2019amass}, BONES-SEED~\cite{bonesseed}, Embody 3D~\cite{mclean2025embody3d}, FineDance~\cite{li2023finedance}, GRAB~\cite{taheri2020grab}, LaFAN1~\cite{harvey2020robust}, OMOMO~\cite{li2023omomo}, and SnapMoGen~\cite{guo2025snapmogen}. We construct our motion corpus through retargeting~\cite{zeng2026scalebfm} and filtering~\cite{guan2026limmt}. Motion tracking pretraining uses 41,187 reference motions retargeted to the Unitree G1, while evaluation of reference motion tracking uses a test set of 11,603 motions held out from training. AtomBFM-pre, AtomBFM-post, and AtomBFM-extended denote the pretrained, post-trained, and extended policies, respectively. Both the policy after post-training and the expanded policy are initialized from the pretrained policy, and post-training uses no reference motion data. We train AtomBFM-pre for 6,600 iterations on eight RTX 4090 GPUs, and AtomBFM-post and AtomBFM-extended for 1,000 iterations each on four RTX 4090 GPUs. We use 4,096 parallel environments per GPU.

\paragraph*{Baselines.}
For whole-body motion tracking, we compare against ScaleBFM~\cite{zeng2026scalebfm}, MaskedMimic~\cite{tessler2024maskedmimic}, HOVER~\cite{he2025hover}, SONIC~\cite{luo2025sonic}, and HoloMotion~\cite{chen2026holomotion}. For direct control, where targets are specified without reference motions, we compare against MaskedMimic, HOVER, and AnyBody~\cite{li2026anybody}. We use the publicly released checkpoints of SONIC and HoloMotion. ScaleBFM and AnyBody are retrained based on their official G1 implementations, while MaskedMimic and HOVER are retrained with adaptation to G1. Retrained methods use the same training set as AtomBFM.

\paragraph*{Evaluation tasks.}
We evaluate three types of tasks.
\begin{itemize}
    \item \textbf{Motion tracking.} Reference motions provide the target values. We evaluate whole-body tracking with all basic atoms active, and tracking with $k$ randomly selected atoms. For the latter, $k$ is evenly distributed from 1 to 30, and only active targets are evaluated.
    \item \textbf{Direct control.} We use predefined commands to evaluate individual atoms with static targets that remain fixed and dynamic targets that vary over time. We also evaluate the joint execution of multiple targets, including root and body targets, and online target editing, where targets are added, removed, or modified during execution.
    \item \textbf{Control vocabulary extension.} We evaluate control accuracy on five new atoms and the extended policy's performance on the motion tracking tasks.
\end{itemize}

\begin{figure}[tbp]
    \centering
    \includegraphics[width=\linewidth]{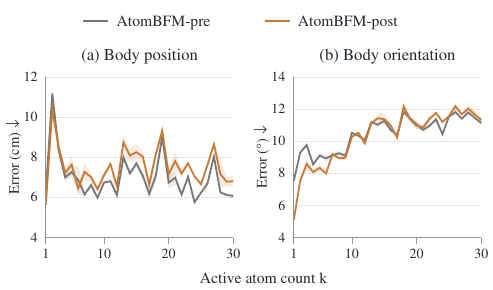}
    \caption{\textbf{Tracking with $k$ active atoms.} Position and orientation errors are measured on the selected body atoms.}
    \label{fig:subset_tracking}
\end{figure}

\paragraph*{Metrics and evaluation protocol.}
Whole-body tracking is measured using mean per-keypoint position error (MPKPE), mean per-keypoint rotation error (MPKRE), and mean absolute error in joint angles (J-MAE). Other tasks are evaluated separately for each commanded physical quantity, with position and angular errors reported in centimeters and degrees, respectively. Results are reported as means and sample standard deviations over five evaluation seeds with independent observation noise. Shaded bands indicate $\pm1$ standard deviation. Bold marks the lowest mean error per column in Tables~\ref{tab:whole_body_tracking}, \ref{tab:direct_control}, and~\ref{tab:post_training_ablation}.

\begin{figure*}[t]
    \centering
    \includegraphics[width=\textwidth]{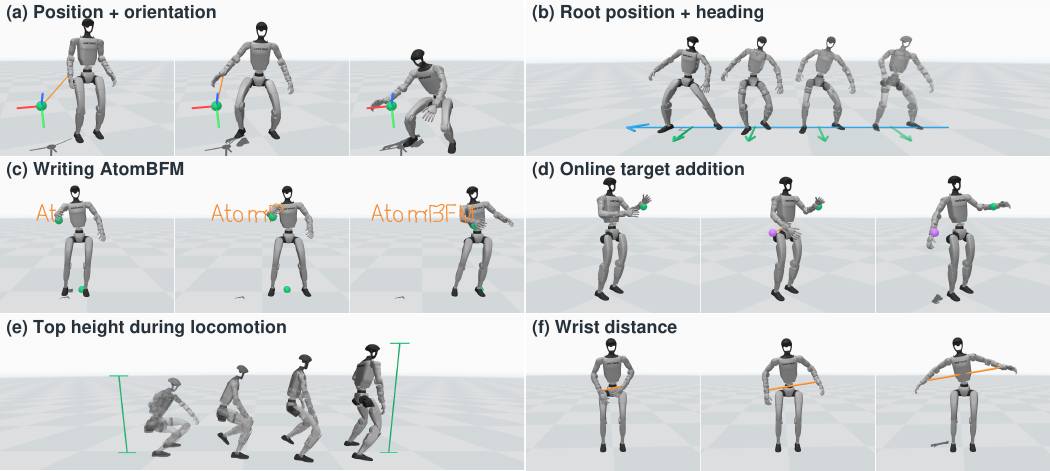}
    \caption{\textbf{AtomBFM in simulation.} (a) Reaching a specified wrist position and orientation. (b) Moving along a path with root heading perpendicular to the direction of travel. (c) Following a wrist trajectory to write AtomBFM while controlling root position and heading. (d) Adding a second wrist target (purple) during execution. (e) Adjusting top height to specified values during locomotion. (f) Executing three different wrist distance targets.}
    \label{fig:simulation_actions}
\end{figure*}

\input{tables/vocabulary_extension}

\subsection{Motion Tracking}
\label{sec:tracking_composition_results}

\paragraph*{Whole-body motion tracking.}
As shown in Table~\ref{tab:whole_body_tracking}, AtomBFM-pre achieves the lowest whole-body position error among the compared methods, while maintaining comparable rotation and joint angle tracking accuracy. After reference-free post-training, AtomBFM-post achieves an MPKPE of 7.39~cm, still below those of external baselines.

\paragraph*{Tracking with selected atoms.}
Figure~\ref{fig:subset_tracking} shows position and orientation tracking errors as the number of active atoms $k$ varies from 1 to 30. Position error fluctuates without a sustained upward trend, whereas orientation error generally increases with $k$. AtomBFM-post maintains tracking performance close to AtomBFM-pre across different numbers of active atoms. Together with the whole-body tracking results, these findings demonstrate that AtomBFM supports both full reference tracking and tracking of flexibly selected targets, and retains this capability after post-training.

\begin{figure}[tbp]
    \centering
    \includegraphics[width=\linewidth]{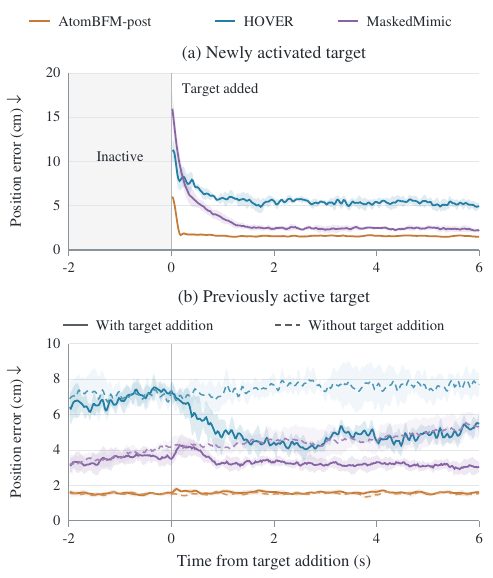}
    \caption{\textbf{Online target addition.} Position errors of (a) newly activated targets and (b) previously active targets are aligned to the addition time at $t=0$. In (b), solid and dashed lines denote trials with target addition and paired control trials that continue tracking the original targets without adding new ones, respectively.}
    \label{fig:online_target_addition}
\end{figure}

\input{tables/post_training_ablation}

\subsection{Direct Control}
\label{sec:task_specified_results}

AtomBFM-post achieves static and dynamic position errors of 2.08~cm and 1.38~cm for individual atoms, both less than half those of the strongest external baseline, MaskedMimic (Table~\ref{tab:direct_control}). It also achieves the lowest errors for individual orientation targets and atom combinations. AtomBFM additionally supports joint control of absolute root XY position and body targets, which the evaluated baseline interfaces do not support. Figure~\ref{fig:simulation_actions}(a--c) illustrates composed commands for wrist control, locomotion, and writing.

For online target editing, AtomBFM-post achieves Response and Retention errors of 1.77~cm and 1.57~cm, respectively, outperforming the external baselines. Figure~\ref{fig:simulation_actions}(d) illustrates adding a second wrist target. In Figure~\ref{fig:online_target_addition}, AtomBFM reduces the new target's error faster and to a lower level than MaskedMimic and HOVER, while existing target errors remain close to those of paired control trials. These results demonstrate accurate execution of new targets while maintaining tracking of existing targets.

\subsection{Control Vocabulary Extension}
\label{sec:vocabulary_extension_results}

Table~\ref{tab:vocabulary_extension}(a) compares AtomBFM-pre after input expansion but before post-training with AtomBFM-extended. For static targets, errors in top height, body width, and wrist distance decrease from tens of centimeters to below 1~cm, while left and right elbow angle errors decrease from approximately $50^\circ$ to $1.20^\circ$ and $0.88^\circ$, respectively.

The new atoms can also be combined with basic atoms, as illustrated by top height control during locomotion in Figure~\ref{fig:simulation_actions}(e). Figure~\ref{fig:simulation_actions}(f) shows control under different wrist distance targets. Table~\ref{tab:vocabulary_extension}(b) indicates that AtomBFM-extended retains substantial capabilities for whole-body motion tracking and tracking with selected atoms.

\begin{figure}[tbp]
    \centering
    \includegraphics[width=\linewidth]{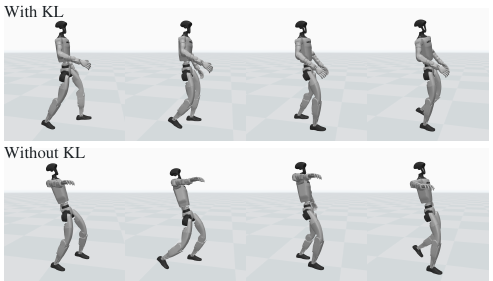}
    \caption{\textbf{Gait comparison with and without KL regularization toward the frozen pretrained policy.} The policy with KL regularization exhibits a more coordinated gait.}
    \label{fig:gait_kl}
\end{figure}

\subsection{Ablation Studies}
\label{sec:ablation_results}

We compare three ablation variants in Table~\ref{tab:post_training_ablation}. Continued pretraining continues motion tracking from AtomBFM-pre, Post from scratch learns direct control from random initialization, and Post w/o KL removes regularization toward the frozen pretrained policy. All three variants use the same number of training iterations as AtomBFM-post.

\input{tables/real_robot}

Post from scratch yields static and dynamic position errors of 74.74~cm and 74.56~cm, compared with 2.08~cm and 1.38~cm for AtomBFM-post. Continued pretraining yields 2.66~cm and 1.90~cm, respectively, with little change from AtomBFM-pre. These results show that pretrained motion priors and post-training guided by task objectives are both important for accurate direct control.

KL regularization helps preserve the whole-body motion prior during post-training. Removing it increases whole-body MPKPE from 7.39~cm to 19.43~cm and raises static and dynamic position errors to 25.60~cm and 24.36~cm, respectively, while also degrading tracking of selected atoms. Figure~\ref{fig:gait_kl} further illustrates the more coordinated gait of the policy with KL.

\subsection{Experiments on a Real Robot}
\label{sec:real_world_experiments}

We evaluate the control capabilities of AtomBFM on a real Unitree G1 robot. The evaluation covers three tasks. Wrist target reaching specifies both wrist position and orientation. Top height during locomotion requires the robot to move while satisfying a height constraint. Online wrist control changes wrist targets during execution. Each task is repeated 10 times, and we record the number of successful trials.

As shown in Table~\ref{tab:real_robot}, AtomBFM succeeds in all trials of the first two tasks and in 9 of 10 trials of Online wrist control. Figure~\ref{fig:teaser} provides qualitative examples of its capabilities for target composition, online adjustment, and control with extended atoms during execution on the real robot.

%% file: tables/whole_body_tracking.tex
\begin{table}[tbp]
\centering
\newcommand{\result}[2]{\mbox{$#1$\,{\fontsize{5.5}{6.5}\selectfont\textpm#2}}}
\caption{\textbf{Whole-body motion tracking.} AtomBFM-pre is trained to reproduce reference motions. Reference-free post-training shifts the objective toward direct target execution, improving direct control accuracy (Table~\ref{tab:direct_control}) while largely retaining whole-body motion tracking capability.}
\label{tab:whole_body_tracking}
\footnotesize
\setlength{\tabcolsep}{1pt}
\renewcommand{\arraystretch}{1.18}
\begin{tabular*}{\linewidth}{@{\extracolsep{\fill}}lrrr@{}}
\toprule
Method & \multicolumn{1}{c}{MPKPE (cm) $\downarrow$} & \multicolumn{1}{c}{MPKRE ($^\circ$) $\downarrow$} & \multicolumn{1}{c}{J-MAE ($^\circ$) $\downarrow$} \\
\midrule
ScaleBFM~\cite{zeng2026scalebfm} & \result{7.58}{0.02} & \result{11.03}{0.02} & \result{7.77}{0.00} \\
MaskedMimic~\cite{tessler2024maskedmimic} & \result{12.37}{0.08} & \result{10.24}{0.03} & \result{5.70}{0.01} \\
HOVER~\cite{he2025hover} & \result{29.86}{0.06} & \result{29.49}{0.04} & \result{14.78}{0.01} \\
SONIC~\cite{luo2025sonic} & \result{17.32}{0.04} & \result{\mathbf{9.99}}{0.01} & \result{5.70}{0.01} \\
HoloMotion~\cite{chen2026holomotion} & \result{18.14}{0.02} & \result{12.82}{0.02} & \result{\mathbf{4.77}}{0.00} \\
\midrule
AtomBFM-pre & \result{\mathbf{6.50}}{0.02} & \result{11.25}{0.02} & \result{7.76}{0.00} \\
AtomBFM-post & \result{7.39}{0.07} & \result{11.64}{0.04} & \result{7.75}{0.01} \\
\bottomrule
\end{tabular*}
\end{table}

%% file: tables/direct_control.tex
\begin{table*}[t]
\centering
\newcommand{\result}[2]{\mbox{$#1$\,{\fontsize{5.5}{6.5}\selectfont\textpm#2}}}
\caption{\textbf{Direct control performance on static and dynamic commands for individual atoms, atom combinations, root--body coordination, and online target changes.} Position and orientation errors are reported in cm and degree, respectively. For online changes, `Response' measures position error on added or modified targets, while `Retention' measures that on unchanged active targets. Dashes indicate command settings unsupported by the evaluated methods.}
\label{tab:direct_control}
\fontsize{8}{10}\selectfont
\setlength{\tabcolsep}{1.2pt}
\renewcommand{\arraystretch}{1.15}
\begin{tabular*}{\linewidth}{@{\extracolsep{\fill}}l*{11}{c}@{}}
\toprule
 & \multicolumn{4}{c}{Individual atom control} & \multicolumn{2}{c}{\raisebox{-0.7\baselineskip}[0pt][0pt]{Atom combinations}} & \multicolumn{3}{c}{\raisebox{-0.7\baselineskip}[0pt][0pt]{Root--body coordination}} & \multicolumn{2}{c}{\raisebox{-0.7\baselineskip}[0pt][0pt]{Online changes}} \\
\cmidrule(lr){2-5}
 & \multicolumn{2}{c}{Static} & \multicolumn{2}{c}{Dynamic} & \multicolumn{2}{c}{} & \multicolumn{3}{c}{} & \multicolumn{2}{c}{} \\
\cmidrule(lr){2-3}\cmidrule(lr){4-5}\cmidrule(lr){6-7}\cmidrule(lr){8-10}\cmidrule(lr){11-12}
Method & Pos. $\downarrow$ & Ori. $\downarrow$ & Pos. $\downarrow$ & Ori. $\downarrow$ & Pos. $\downarrow$ & Ori. $\downarrow$ & Root XY $\downarrow$ & Body pos. $\downarrow$ & Body ori. $\downarrow$ & Response $\downarrow$ & Retention $\downarrow$ \\
\midrule
MaskedMimic~\cite{tessler2024maskedmimic} & \result{4.77}{0.26} & \result{5.74}{0.11} & \result{5.02}{0.08} & \result{5.44}{0.11} & \result{2.63}{0.06} & \result{4.87}{0.13} & \textemdash & \textemdash & \textemdash & \result{2.99}{0.14} & \result{3.44}{0.11} \\
HOVER~\cite{he2025hover} & \result{9.39}{0.22} & \textemdash & \result{9.13}{0.34} & \textemdash & \result{7.37}{0.05} & \textemdash & \textemdash & \textemdash & \textemdash & \result{5.61}{0.12} & \result{5.61}{0.12} \\
AnyBody~\cite{li2026anybody} & \result{11.12}{0.40} & \textemdash & \result{11.96}{1.71} & \textemdash & \result{10.85}{0.27} & \textemdash & \textemdash & \textemdash & \textemdash & \result{12.33}{0.37} & \result{11.58}{0.17} \\
\midrule
AtomBFM-pre & \result{2.65}{0.02} & \result{5.12}{0.03} & \result{1.92}{0.01} & \result{4.21}{0.01} & \result{2.41}{0.02} & \result{4.52}{0.02} & \result{\mathbf{1.42}}{0.03} & \result{2.46}{0.02} & \result{\mathbf{4.21}}{0.01} & \result{2.40}{0.02} & \result{2.41}{0.02} \\
AtomBFM-post & \result{\mathbf{2.08}}{0.02} & \result{\mathbf{3.35}}{0.01} & \result{\mathbf{1.38}}{0.01} & \result{\mathbf{3.06}}{0.02} & \result{\mathbf{1.96}}{0.05} & \result{\mathbf{3.79}}{0.01} & \result{2.11}{0.01} & \result{\mathbf{1.81}}{0.02} & \result{4.22}{0.04} & \result{\mathbf{1.77}}{0.01} & \result{\mathbf{1.57}}{0.02} \\
\bottomrule
\end{tabular*}
\end{table*}

%% file: tables/vocabulary_extension.tex
\begin{table}[tbp]
\centering
\newcommand{\result}[2]{\mbox{$#1$\,{\fontsize{5.5}{6.5}\selectfont\textpm#2}}}
\caption{\textbf{Control vocabulary extension.} AtomBFM-pre denotes the pretrained policy after input expansion with new columns initialized to zero in (a), and the original pretrained policy in (b).}
\label{tab:vocabulary_extension}
\fontsize{8}{10}\selectfont
\setlength{\tabcolsep}{2pt}
\renewcommand{\arraystretch}{1.12}
\begin{tabular*}{\linewidth}{@{\extracolsep{\fill}}lcc@{}}
\toprule
Error $\downarrow$ & AtomBFM-pre & AtomBFM-extended \\
\midrule
\multicolumn{3}{l}{\textit{(a) Static control with extended atoms}} \\
Top height (cm) & \result{29.77}{0.01} & \result{0.70}{0.09} \\
Body width (cm) & \result{38.41}{0.01} & \result{0.61}{0.01} \\
Wrist distance (cm) & \result{29.34}{0.05} & \result{0.52}{0.01} \\
Left elbow angle ($^\circ$) & \result{50.09}{0.04} & \result{1.20}{0.03} \\
Right elbow angle ($^\circ$) & \result{49.15}{0.06} & \result{0.88}{0.01} \\
\midrule
\multicolumn{3}{l}{\textit{(b) Base capabilities}} \\
Whole-body MPKPE (cm) & \result{6.50}{0.02} & \result{8.69}{0.07} \\
Selected atoms Pos. (cm) & \result{6.94}{0.07} & \result{8.46}{0.08} \\
Selected atoms Ori. ($^\circ$) & \result{10.52}{0.03} & \result{11.74}{0.03} \\
\bottomrule
\end{tabular*}
\end{table}

%% file: tables/post_training_ablation.tex
\begin{table*}[t]
\centering
\newcommand{\result}[2]{\mbox{$#1$\,{\fontsize{5.5}{6.5}\selectfont\textpm#2}}}
\caption{\textbf{Ablation of the post-training recipe.} Continued pretraining retains the motion tracking objective. Post from scratch uses random initialization, and Post w/o KL removes regularization toward the frozen pretrained policy. Columns for selected atoms use the evaluation in Sec.~\ref{sec:tracking_composition_results}. Direct control columns follow Table~\ref{tab:direct_control} and reproduce its pre/post results.}
\label{tab:post_training_ablation}
\fontsize{8.5}{10.5}\selectfont
\setlength{\tabcolsep}{2pt}
\renewcommand{\arraystretch}{1.0}
\begin{tabular*}{\linewidth}{@{\extracolsep{\fill}}l*{7}{c}@{}}
\toprule
 & \multicolumn{3}{c}{Base capabilities} & \multicolumn{4}{c}{Direct control} \\
\cmidrule(lr){2-4}\cmidrule(lr){5-8}
 & Whole-body & \multicolumn{2}{c}{Selected atoms} & \multicolumn{2}{c}{Static} & \multicolumn{2}{c}{Dynamic} \\
\cmidrule(lr){2-2}\cmidrule(lr){3-4}\cmidrule(lr){5-6}\cmidrule(lr){7-8}
Variant & MPKPE (cm) $\downarrow$ & Pos. (cm) $\downarrow$ & Ori. ($^\circ$) $\downarrow$ & Pos. (cm) $\downarrow$ & Ori. ($^\circ$) $\downarrow$ & Pos. (cm) $\downarrow$ & Ori. ($^\circ$) $\downarrow$ \\
\midrule
AtomBFM-pre & \result{\mathbf{6.50}}{0.02} & \result{\mathbf{6.94}}{0.07} & \result{10.52}{0.03} & \result{2.65}{0.02} & \result{5.12}{0.03} & \result{1.92}{0.01} & \result{4.21}{0.01} \\
\midrule
Continued pretraining & \result{6.74}{0.02} & \result{7.10}{0.03} & \result{10.56}{0.02} & \result{2.66}{0.02} & \result{4.26}{0.04} & \result{1.90}{0.01} & \result{3.13}{0.01} \\
Post from scratch & \result{111.63}{0.01} & \result{113.15}{0.01} & \result{77.75}{0.03} & \result{74.74}{0.12} & \result{39.51}{0.86} & \result{74.56}{0.70} & \result{41.37}{3.26} \\
Post w/o KL & \result{19.43}{0.12} & \result{20.42}{0.13} & \result{19.53}{0.04} & \result{25.60}{0.74} & \result{\mathbf{2.34}}{0.04} & \result{24.36}{1.13} & \result{\mathbf{2.13}}{0.04} \\
\midrule
AtomBFM-post & \result{7.39}{0.07} & \result{7.52}{0.06} & \result{\mathbf{10.45}}{0.03} & \result{\mathbf{2.08}}{0.02} & \result{3.35}{0.01} & \result{\mathbf{1.38}}{0.01} & \result{3.06}{0.02} \\
\bottomrule
\end{tabular*}
\end{table*}

%% file: tables/real_robot.tex
\begin{table}[t]
\centering
\caption{\textbf{Real robot evaluation with 10 trials per task.} Related demonstrations are shown in Figure~\ref{fig:teaser}(f), (a), and (f), respectively.}
\label{tab:real_robot}
\small
\renewcommand{\arraystretch}{1.15}
\begin{tabular*}{\linewidth}{@{\extracolsep{\fill}}lr@{}}
\toprule
Task & Successful trials \\
\midrule
Wrist target reaching & 10/10 \\
Top height during locomotion & 10/10 \\
Online wrist control & 9/10 \\
\bottomrule
\end{tabular*}
\end{table}

%% file: sec/5_conclusion.tex
\section{Conclusion}
\label{sec:conclusion}

We introduced AtomBFM, a humanoid behavior foundation model that enables accurate execution of user targets through composable and extensible control atoms. Motion tracking pretraining combines partial commands with whole-body reference rewards to establish a coordination prior. Reference-free post-training then improves direct control accuracy using targets from the robot model and task rewards. The same post-training procedure extends control to new quantities without motion demonstrations. Simulation and real robot experiments validate AtomBFM's accurate target execution, flexible target composition, online target modification, and control with extended atoms.

%% file: sec/X_suppl.tex
\renewcommand{\theHsection}{supp.\arabic{section}}
\renewcommand{\theHfigure}{supp.\arabic{figure}}
\renewcommand{\theHtable}{supp.\arabic{table}}
\setcounter{section}{0}
\setcounter{figure}{0}
\setcounter{table}{0}
\renewcommand{\thesection}{\Alph{section}}
\renewcommand{\thefigure}{S\arabic{figure}}
\renewcommand{\thetable}{S\arabic{table}}
\twocolumn[\centering\Large\bfseries Supplementary Material\par\vspace{0.5em}]

\input{sec/supp_command_policy}
\input{sec/supp_training_details}
\input{sec/supp_evaluation_protocols}
\input{sec/supp_additional_results}

%% file: sec/supp_command_policy.tex
\section{Command Representation and\texorpdfstring{\\}{ }Policy Architecture}
\label{sec:supp_command_policy}

\paragraph*{Command representation.}
A command selects which quantities to control and specifies when each target should be reached. For example, tracking a right wrist position trajectory while maintaining a fixed root heading activates the same two atoms at every target time. Only the wrist position target changes. The command encoder computes the features in Table~\ref{tab:supp_atom_features} from the targets and the current robot pose. For body orientation, $R^\star$ and $R$ denote the target and current rotations expressed in the current root frame. The function $\rho$ concatenates the first and third columns of a rotation matrix into a six-dimensional vector. The command input has six time slots. In the base vocabulary, each slot contains 245 target features, 30 atom activation indicators, and one relative time offset, for a total of 276 dimensions. The activation indicators are identical across slots. When used, the slot validity mask is supplied separately and does not count toward these 276 dimensions. Each of the five new atoms adds one scalar feature and one activation indicator, increasing the input dimension per slot to 286.

\begin{table*}[t]
    \centering
    \caption{\textbf{Target features for each control atom.} A star denotes a target, and $\Delta$ denotes the target minus the current value. Heading differences are taken modulo $2\pi$. The root frame is centered at the pelvis and rotates with it. The heading frame has the same origin but follows only the pelvis yaw, with its vertical axis aligned with world up. Lengths are in meters and angles in radians.}
    \label{tab:supp_atom_features}
    \small
    \begin{tabular*}{\textwidth}{@{\extracolsep{\fill}}lllc@{}}
        \toprule
        Control atom & Target features & Frame or measurement axis & Dim.\ per atom \\
        \midrule
        Body position ($\times 13$) & Target position $p^\star$, position error $p^\star-p$ & Current root & $3+3$ \\
        Body orientation ($\times 13$) & Target rotation $\rho(R^\star)$, relative rotation $\rho(R^\star R^\top)$ & Current root & $6+6$ \\
        Root horizontal position & Horizontal displacement to target & Heading & 2 \\
        Root height & Pelvis height error $\Delta h_{\mathrm{pelvis}}$ & World vertical & 1 \\
        Root heading & $\sin\Delta\psi,\ \cos\Delta\psi$ & About world vertical & 2 \\
        Root tilt & World up unit vector expressed in each frame & Target and current root & $3+3$ \\
        \midrule
        Top height & Height error at the robot's highest point $\Delta h_{\mathrm{top}}$ & World vertical & 1 \\
        Body width & Lateral span error $\Delta w$ & Pelvis lateral axis & 1 \\
        Wrist distance & Distance error between the wrists $\Delta d_{\mathrm{wrists}}$ & Frame independent & 1 \\
        Left elbow angle & Left elbow angle error $\Delta q_{\mathrm{left}}$ & Joint coordinate & 1 \\
        Right elbow angle & Right elbow angle error $\Delta q_{\mathrm{right}}$ & Joint coordinate & 1 \\
        \bottomrule
    \end{tabular*}
\end{table*}

\paragraph*{Policy architecture.}
The policy receives three 64-dimensional proprioceptive observations and a history buffer containing three 29-dimensional actions. Each observation contains the gravity direction in the root frame, root angular velocity, joint position offsets from the default pose, and joint velocities. The policy embeds the three observations and the two intervening actions separately, interleaves them in temporal order, and appends a learned readout token. A shared linear layer projects each command slot to a command token. Each of the four Transformer blocks applies self-attention to the observation, action, and readout tokens, followed by cross-attention to the command tokens. Each block uses four attention heads, with an embedding width and a SwiGLU feedforward width of 256. A linear head maps the final readout token to a 29-dimensional action at 50~Hz. The action components are scaled per joint and added to the default joint angles to obtain targets for the PD controller. During training, a separate Transformer critic receives privileged observations including root height and local body poses and velocities. Its task input comes from reference motions during pretraining and from control commands during post-training.

%% file: sec/supp_training_details.tex
\section{Data and Training Details}
\label{sec:supp_training_details}

\paragraph*{Motion data.}
As a final filtering step, we remove 17 clips with motion discontinuities from the 41,204 candidate training clips, leaving 41,187 for pretraining. The 11,603 held-out motions are used only for tracking evaluation. Neither post-training run uses reference motions. \mbox{Tables~\ref{tab:supp_training_setup} and~\ref{tab:supp_training_randomization} summarize the training settings.}

\begin{table}[!t]
    \centering
    \caption{\textbf{Simulation and optimization settings.} Post and extended both start from the final pretrained policy and inherit its optimizer state and learning rates.}
    \label{tab:supp_training_setup}
    \small
    \setlength{\tabcolsep}{3pt}
    \begin{tabular*}{\linewidth}{@{\extracolsep{\fill}}lccc@{}}
        \toprule
        Setting & Pre & Post & Extended \\
        \midrule
        Initialization & Random & Pre & Pre (expanded) \\
        RTX 4090 GPUs & 8 & 4 & 4 \\
        Training updates & 6,600 & 1,000 & 1,000 \\
        Environment steps (billions) & 13.84 & 1.05 & 1.05 \\
        Initial actor learning rate & $2\times10^{-5}$ & \multicolumn{2}{c}{Inherited} \\
        Initial critic learning rate & $10^{-3}$ & \multicolumn{2}{c}{Inherited} \\
        Frozen policy KL weight $\lambda_{\mathrm{KL}}$ & --- & 1.0 & 1.0 \\
    \end{tabular*}\par
    \begin{tabular*}{\linewidth}{@{\extracolsep{\fill}}lr@{}}
        \midrule
        \textit{Shared settings} & Value \\
        \midrule
        Physics time step & 5 ms \\
        Physics steps per action & 4 \\
        Environments per GPU & 4,096 \\
        Rollout steps per environment & 64 \\
        Optimizer & Adam \\
        PPO epochs per update & 2 \\
        Minibatches per epoch & 32 \\
        Discount factor $\gamma$ & 0.99 \\
        GAE parameter $\lambda$ & 0.95 \\
        PPO clipping threshold & 0.2 \\
        Maximum gradient norm & 1.0 \\
        Value loss coefficient & 1.0 \\
        Entropy coefficient & 0.005 \\
        Value clipping & Enabled \\
        Target KL for learning rate adaptation & 0.01 \\
        \bottomrule
    \end{tabular*}
\end{table}

\paragraph*{Command sampling during pretraining.}
For each episode, we sample a reference motion and choose one of five command types with equal probability: a full command or a command with 1, 2--3, 4--9, or 10--30 active atoms. Within each range, we sample the number of atoms uniformly. For the first 200 updates, we select atoms uniformly at the chosen size. Thereafter, when several combinations are possible, we sample uniformly with probability 0.2. Otherwise, we draw 32 candidate combinations and sample among them using tracking errors collected during training. In both training stages, the first five command slots have offsets of 0, 1, 2, 3, and 4 control steps. The sixth offset is drawn uniformly from 5 to 32 steps (0.10--0.64~s ahead). During pretraining, targets at these offsets come from the reference motion. Each episode starts from a sampled reference state and lasts up to 10~s. It ends earlier if the reference clip ends or if any tracked body part deviates from its reference position by more than 0.5~m.

\paragraph*{Command sampling during post-training.}
AtomBFM-post samples one or two atoms with equal probability. AtomBFM-extended samples four command types equally: basic atoms only, one new atom, one new and one basic atom, or two new atoms. Root position targets are sampled relative to the initial horizontal position, with radius uniform on $[0,8]$~m and azimuth uniform on $[0,2\pi)$. Root height is uniform on $[0.30,0.80]$~m, the heading offset is uniform on $[-\pi,\pi]$, and the tilt direction is uniform over a spherical cap of half-angle $60^\circ$. For body and new atoms, we sample joint angles within the G1 joint limits and obtain targets from the resulting robot configurations. Half the episodes use a fixed target. In the other half, we sample two endpoints for the selected atoms and interpolate over a shared duration. Speed and acceleration are limited to 1.5~m/s and 2~m/s$^2$ for lengths, and 1.5~rad/s and 3~rad/s$^2$ for angles. Each episode starts from the default standing pose and runs for 7~s unless a numerical failure occurs.

\begin{table}[!htbp]
    \centering
    \caption{\textbf{Training randomization.} The notation $\pm b$ denotes uniform sampling on $[-b,b]$, componentwise for $(x,y,z)$ triplets.}
    \label{tab:supp_training_randomization}
    \small
    \begin{tabular*}{\linewidth}{@{\extracolsep{\fill}}ll@{}}
        \toprule
        Quantity (unit) & Range \\
        \midrule
        \multicolumn{2}{l}{\textit{At environment initialization}} \\
        Static friction coefficient & $[0.3,1.6]$ \\
        Dynamic friction coefficient & $[0.3,1.2]$ \\
        Joint zero offset (rad) & $\pm0.01$ \\
        Torso center of mass offset (m) & $\pm(0.025,0.05,0.05)$ \\
        Added mass per wrist (kg) & $[0,1]$ \\
        \midrule
        \multicolumn{2}{l}{\textit{Root velocity perturbations every 1--3 s}} \\
        Linear velocity (m/s) & $\pm(0.5,0.5,0.2)$ \\
        Angular velocity (rad/s) & $\pm(0.52,0.52,0.78)$ \\
        \midrule
        \multicolumn{2}{l}{\textit{Noise on each proprioceptive observation}} \\
        Projected gravity & $\pm0.05$ \\
        Root angular velocity (rad/s) & $\pm0.2$ \\
        Joint angle (rad) & $\pm0.01$ \\
        Joint velocity (rad/s) & $\pm0.5$ \\
        \bottomrule
    \end{tabular*}
\end{table}

\paragraph*{Rewards.}
Table~\ref{tab:supp_rewards} gives the reward weights and tracking scales. For the first 1,000 pretraining updates, the reference and atom weights are $(\alpha,\beta)=(1,0)$. We vary them linearly to $(0.25,1)$ over the next 1,000 updates and hold them fixed thereafter. For the reference body terms, we average squared errors over the pelvis and 13 body parts before applying the exponential kernel. During post-training, we average the broad and fine tracking rewards over the active atoms. Each valid control step earns one success bonus if all active targets are within tolerance. In both stages, the action change penalty uses the squared norm of the difference between consecutive actions, and the joint limit penalty sums excursions beyond the soft joint limits.

\begin{table*}[!tp]
    \centering
    \caption{\textbf{Reward weights and tracking scales.} Panel (a) lists environment reward weights. Panel (b) gives the scale $\sigma$ in $\exp[-(e/\sigma)^2]$. The fine scale also serves as the per-atom tolerance for the joint success reward. A dash marks an unused term or atom.}
    \label{tab:supp_rewards}
    \small
    \begin{minipage}[t]{0.48\textwidth}
        \centering
        \textbf{(a) Reward weights}\par\smallskip
        \setlength{\tabcolsep}{2pt}
        \begin{tabular*}{\linewidth}{@{\extracolsep{\fill}}lcc@{}}
            \toprule
            Term & Pre & Post / Extended \\
            \midrule
            \multicolumn{3}{l}{\textit{Whole-body reference (scale $\sigma$)}} \\
            Pelvis height (0.30 m) & $0.5\alpha$ & --- \\
            Body position (0.30 m) & $\alpha$ & --- \\
            Body orientation (0.40 rad) & $\alpha$ & --- \\
            Body linear velocity (1.00 m/s) & $\alpha$ & --- \\
            Body angular velocity (3.14 rad/s) & $\alpha$ & --- \\
            \midrule
            \multicolumn{3}{l}{\textit{Selected atoms}} \\
            Single-scale tracking & $\beta$ & --- \\
            Broad / fine tracking & --- & 0.5 each \\
            All active targets within tolerance & --- & 1 \\
            \midrule
            \multicolumn{3}{l}{\textit{Auxiliary terms}} \\
            Action change & $-0.10$ & $-0.10$ \\
            Joint limit violation & $-10$ & $-10$ \\
            Survival & 1 & 1 \\
            \bottomrule
        \end{tabular*}
    \end{minipage}\hfill
    \begin{minipage}[t]{0.49\textwidth}
        \centering
        \textbf{(b) Selected-atom tracking scales}\par\smallskip
        \setlength{\tabcolsep}{2pt}
        \begin{tabular*}{\linewidth}{@{\extracolsep{\fill}}lccc@{}}
            \toprule
            & Pre & \multicolumn{2}{c}{Post / Extended} \\
            \cmidrule(l){3-4}
            Quantity (unit) & Single & Broad & Fine / tolerance \\
            \midrule
            Body position (m) & 0.15 & 8.00 & 0.05 \\
            Body orientation (rad) & 0.40 & $\pi$ & $\pi/12$ \\
            Root horizontal position (m) & 0.30 & 8.00 & 0.10 \\
            Root height (m) & 0.10 & 0.50 & 0.05 \\
            Root heading (rad) & 0.40 & $\pi$ & $\pi/18$ \\
            Root tilt (rad) & 0.40 & $\pi/3$ & $\pi/18$ \\
            \midrule
            Top height (m) & --- & 0.50 & 0.05 \\
            Body width (m) & --- & 1.00 & 0.05 \\
            Wrist distance (m) & --- & 1.00 & 0.05 \\
            Left / right elbow angle (rad) & --- & $\pi$ & $\pi/12$ \\
            \bottomrule
        \end{tabular*}
    \end{minipage}
\end{table*}

%% file: sec/supp_evaluation_protocols.tex
\section{Evaluation Protocols and Baselines}
\label{sec:supp_evaluation_protocols}

\paragraph*{Evaluation protocol.}
We evaluate each checkpoint on the same test commands across five observation noise seeds. At evaluation, we use the noise ranges in Table~\ref{tab:supp_training_randomization} for joint positions, joint velocities, and root angular velocity. Projected gravity is not perturbed. We compute tracking errors from the simulator state before observation noise is added and report the mean and sample standard deviation across seeds. For whole-body tracking (Table~\ref{tab:whole_body_tracking} in the main paper), we average errors over valid frames within each clip and then across clips, including those with tracking failures. For tracking with randomly selected atoms, we group commands by the number of active atoms $k$, from 1 to 30. At each $k$, we compute position and orientation errors separately over the selected body atoms.

\begin{table}[!htbp]
    \centering
    \caption{\textbf{Scoring protocol for direct control.} Windows are measured from the start of the trial. Counts are per evaluation seed.}
    \label{tab:supp_direct_scoring}
    \small
    \setlength{\tabcolsep}{2pt}
    \begin{tabular*}{\linewidth}{@{\extracolsep{\fill}}llcr@{}}
        \toprule
        Task & Metric & Window (s) & Instances \\
        \midrule
        Single atom, static & Position & 4--8 & 48 \\
                           & Orientation & 4--8 & 84 \\
        \addlinespace[2pt]
        Single atom, dynamic & Position & 2--12 & 24 \\
                             & Orientation & 2--12 & 42 \\
        \addlinespace[2pt]
        Atom combinations & Position & 4--8 & 24 \\
                          & Orientation & 4--8 & 54 \\
        \addlinespace[2pt]
        Root--body              & Root XY & Final hold & 24 \\
        coordination            & Body position & Final hold & 36 \\
                                & Body orientation & Final hold & 24 \\
        \addlinespace[2pt]
        Online changes & Response & 6--10 & 24 \\
                       & Retention & 6--10 & 36 \\
        \bottomrule
    \end{tabular*}
\end{table}

\paragraph*{Direct control.}
Table~\ref{tab:supp_direct_scoring} gives the scoring window and instance count for each column of Table~\ref{tab:direct_control} in the main paper. Within a column, we use only test instances whose complete command is supported by every method compared in that column. We average errors over the scoring window, first giving equal weight to active atoms of the same quantity within each instance, then giving equal weight to instances within each seed. For root--body coordination, we score the final hold from 8 to 12\,s, except in trials where the robot moves before reaching, which are scored from 10 to 12\,s. Online commands change at 6\,s. Over the next 4\,s, `Response' measures position error on newly added or modified targets, while `Retention' measures position error on targets that remain active and unchanged. Trials that only remove a target contribute to `Retention' alone. For Table~\ref{tab:vocabulary_extension}(a) in the main paper, we score static targets from 4 to 8\,s, using 27 targets for top height, 37 each for body width and wrist distance, and 31 for each elbow angle.

\paragraph*{Baselines.}
Tables~\ref{tab:supp_training_setup} and~\ref{tab:supp_baseline_budgets} report environment transitions for AtomBFM and the baselines, respectively. All retrained baselines use the same motion training set as AtomBFM. For methods trained in multiple stages, the teacher and distillation stages are counted separately. We evaluate SONIC and HoloMotion using their released G1 checkpoints.

\medskip\noindent\begin{minipage}{\columnwidth}
    \centering
    \captionsetup{hypcap=false}\captionof{table}{\textbf{Baseline checkpoints and training budgets.} Stage suffixes denote motion tracking (MT), tracking teacher (T), student distillation (S), joint command distillation (JC), and keypoint distillation (KP). Budgets are in billions of environment transitions. A dash means no retraining.}
    \label{tab:supp_baseline_budgets}
    \small
    \setlength{\tabcolsep}{2pt}
    \begin{tabular*}{\linewidth}{@{\extracolsep{\fill}}lr@{}}
        \toprule
        Method-stage & Transitions (B) \\
        \midrule
        \multicolumn{2}{@{}l}{\emph{Retrained from the official G1 implementation}} \\
        ScaleBFM-MT & 13.84 \\
        AnyBody-T & 6.29 \\
        AnyBody-JC & 1.89 \\
        AnyBody-KP & 5.66 \\
        \midrule
        \multicolumn{2}{@{}l}{\emph{Adapted to G1 and retrained}} \\
        MaskedMimic-T & 8.39 \\
        MaskedMimic-S & 2.73 \\
        HOVER-T & 9.83 \\
        HOVER-S & 0.82 \\
        \midrule
        \multicolumn{2}{@{}l}{\emph{Public G1 checkpoints}} \\
        SONIC & --- \\
        HoloMotion & --- \\
        \bottomrule
    \end{tabular*}
\end{minipage}\par

\paragraph*{Real-world deployment.}
We deploy AtomBFM on a 29-DoF Unitree G1 humanoid robot. To estimate the root position, we use two VIVE Ultimate Trackers. One is fixed to the floor as a static reference, and the other is mounted on the pelvis. The policy updates joint position targets at 50~Hz, while the low-level interface relays these targets to the joint PD controllers at 200~Hz.
\clearpage

%% file: sec/supp_additional_results.tex
\section{Additional Results}
\label{sec:supp_additional_results}

\paragraph*{Tracking and control with shared targets.}
We compare AtomBFM and MaskedMimic on the same reference motions using position and orientation targets drawn from 26 shared body atoms (Table~\ref{tab:supp_shared_body}). Mean position error is 6.98\,cm for AtomBFM-pre and 7.56\,cm for AtomBFM-post, compared with 12.66\,cm for MaskedMimic. Mean orientation errors are similar across the three policies. Table~\ref{tab:supp_root_wrist_matched} compares AtomBFM with HOVER on two commands that pair a fixed wrist position with a change in either root height or root heading. AtomBFM-post achieves lower errors than HOVER on both the changing root target and the fixed wrist target in both tasks.

\input{tables/supp_shared_body}
\input{tables/supp_root_wrist_matched}

\newpage
\paragraph*{Dynamic tracking of new atoms.}
Table~\ref{tab:supp_dynamic_extension} extends the static evaluation in Table~\ref{tab:vocabulary_extension}(a) of the main paper to targets that vary over time. Post-training reduces tracking error for all five new atoms. For example, when the commanded distance between the wrists varies, the mean error drops from 11.86\,cm at initialization to 0.64\,cm after post-training.

\input{tables/supp_dynamic_extension}

\begin{figure}[!htbp]
    \centering
    \includegraphics[width=\linewidth]{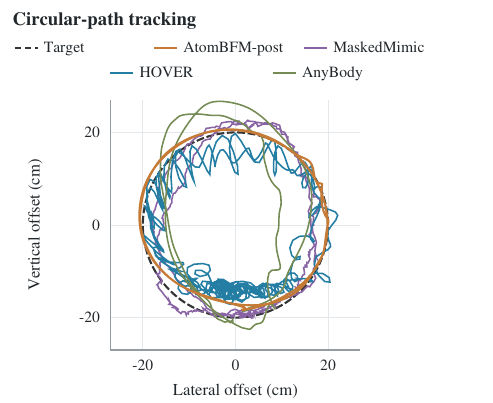}
    \caption{\textbf{Circular wrist tracking.} The target and wrist trajectories are shown in the lateral--vertical plane for the same circular command.}
    \label{fig:supp_circle}
\end{figure}

%% file: tables/supp_shared_body.tex
\begin{table}[htbp]
\centering
\caption{\textbf{Tracking on shared body atoms.} Only the selected position and orientation targets are scored. Entries are means and sample standard deviations across five evaluation seeds.}
\label{tab:supp_shared_body}
\small
\setlength{\tabcolsep}{3pt}
\renewcommand{\arraystretch}{1.12}
\begin{tabular*}{\linewidth}{@{\extracolsep{\fill}}lcc@{}}
\toprule
Method & Pos. (cm) $\downarrow$ & Ori. ($^\circ$) $\downarrow$ \\
\midrule
MaskedMimic & \suppresult{12.66}{0.03} & \suppresult{10.58}{0.02} \\
\midrule
AtomBFM-pre & \suppresult{\mathbf{6.98}}{0.03} & \suppresult{10.40}{0.03} \\
AtomBFM-post & \suppresult{7.56}{0.07} & \suppresult{\mathbf{10.31}}{0.03} \\
\bottomrule
\end{tabular*}
\end{table}

%% file: tables/supp_root_wrist_matched.tex
\begin{table}[!htbp]
    \centering
    \caption{\textbf{Matched root and wrist control.} Tracking errors when wrist position is commanded together with either root height or root heading.}
    \label{tab:supp_root_wrist_matched}
    \small
    \setlength{\tabcolsep}{1.5pt}
    \begin{tabular*}{\linewidth}{@{\extracolsep{\fill}}lcccc@{}}
        \toprule
        & \multicolumn{2}{c}{Height + wrist} & \multicolumn{2}{c}{Heading + wrist} \\
        \cmidrule(lr){2-3}\cmidrule(l){4-5}
        Method & Height (cm) & Wrist (cm) & Heading ($^\circ$) & Wrist (cm) \\
        \midrule
        HOVER & \suppresult{3.53}{0.07} & \suppresult{4.79}{0.20} & \suppresult{4.31}{0.27} & \suppresult{4.57}{0.14} \\
        AtomBFM-pre & \suppresult{2.61}{0.01} & \suppresult{2.46}{0.01} & \suppresult{1.85}{0.02} & \suppresult{2.19}{0.05} \\
        AtomBFM-post & \suppresult{\mathbf{1.66}}{0.02} & \suppresult{\mathbf{0.95}}{0.02} & \suppresult{\mathbf{1.63}}{0.04} & \suppresult{\mathbf{1.35}}{0.03} \\
        \bottomrule
    \end{tabular*}
\end{table}

%% file: tables/supp_dynamic_extension.tex
\begin{table}[!htbp]
    \centering
    \caption{\textbf{Dynamic tracking of new atoms.} Each atom is evaluated on 20 trajectories per seed. AtomBFM-pre uses the expanded input before post-training. Entries are means and sample standard deviations across five evaluation seeds.}
    \label{tab:supp_dynamic_extension}
    \small
    \setlength{\tabcolsep}{3pt}
    \begin{tabular*}{\linewidth}{@{\extracolsep{\fill}}lcc@{}}
        \toprule
        Error $\downarrow$ & AtomBFM-pre & AtomBFM-extended \\
        \midrule
        Top height (cm) & \suppresult{6.69}{0.01} & \suppresult{\mathbf{2.11}}{0.02} \\
        Body width (cm) & \suppresult{8.40}{0.02} & \suppresult{\mathbf{2.04}}{0.03} \\
        Wrist distance (cm) & \suppresult{11.86}{0.06} & \suppresult{\mathbf{0.64}}{0.00} \\
        Left elbow angle ($^\circ$) & \suppresult{26.03}{0.02} & \suppresult{\mathbf{2.62}}{0.01} \\
        Right elbow angle ($^\circ$) & \suppresult{23.18}{0.04} & \suppresult{\mathbf{2.43}}{0.01} \\
        \bottomrule
    \end{tabular*}
\end{table}